%% file: main.tex
\documentclass[10pt]{article}
\usepackage[T1]{fontenc}
\usepackage[utf8]{inputenc}
\usepackage[letterpaper,margin=0.89in,top=0.83in,bottom=0.86in]{geometry}
\usepackage{lmodern,microtype,amsmath,amssymb,booktabs,graphicx,array,placeins,xcolor,xurl,hyperref,caption}
\definecolor{ink}{HTML}{153D56}
\hypersetup{colorlinks=true,linkcolor=ink,citecolor=ink,urlcolor=ink,pdfauthor={Rafal Wrona},pdftitle={What a Full Patch Can Tell Us About a Sparse Transcoder}}
\newcommand{\TC}{\mathrm{TC}}

\title{\textbf{What a Full Patch Can Tell Us\\About a Sparse Transcoder}\\[4pt]\large Native readout responses from local slopes to donor replacement}
\author{Rafa\l{} Wrona\\[-1pt]\small Independent researcher}
\date{December 2026}
\begin{document}
\maketitle

\begin{abstract}
In Gemma-3-270M we replaced one MLP input of a recipient prompt with that of its donor and measured the change in a pronoun logit margin. A public sparse transcoder predicted that change with relative RMS error 0.101. For small edits toward the same donor, its fixed-mask derivative had a readout correlation of 0.449 with the native derivative. We varied the edit size in 29 signal-qualified model--layer--readout cells from five FP32 checkpoints, keeping layer, prompts and downstream computation fixed. At 5\% of the donor displacement the native first-order (Taylor) prediction had lower error in every cell. At the donor endpoint the transcoder beat Taylor in 25, but Taylor is a weak comparator there (median error 0.942, close to that of predicting no change). Four evaluations of the native Jacobian along the edit path (IG4) had lower error than the transcoder in all 23 cells where we measured them, and a ridge map fitted on FIT records did in 13 of 29. We also compared the transcoder with native MLP neurons, keeping as many per endpoint as it has active gated features on average. The result depends on how the neurons are centered. With a general-text center the transcoder won in all four cells selected as endpoint successes, two by small margins. With a center from unlabelled task prompts, native neurons won in two of five cells and three differences were unresolved.
\end{abstract}

\section{One layer, two predictions}
Take two prompts that differ in a person's name and end with \emph{was tired after the long trip, so}. We replace the input to one final-token MLP in the first prompt by the corresponding input from the second, leaving the recipient's earlier context and residual bypass as they were, and record how far its logit margin for \emph{she} over \emph{he} moves. Then we make one twentieth of the same move. It would be natural to expect a method that predicts the first change well to do well on the second.

At layer 15 of Gemma-3-270M it does not. On a dedicated sample of 256 name blocks, the public transcoder predicted the effect of the full donor displacement with readout error 0.101 and the native first-order expansion with error 1.300 (an error of one is what predicting no change gives). At one twentieth of the displacement the errors were 1.175 for the transcoder and 0.121 for the expansion. Prompts, native branch, downstream network and units are the same in both comparisons. They differ only in the distance traveled in input space.

Circuit analysis uses a transcoder in both ways. A finite intervention can turn a feature on or off, whereas a frozen-mask linearization keeps its membership fixed. A transcoder might predict the endpoint well because those switches add up, even where its initial slopes are inaccurate. The endpoint might also simply be easy to predict from the prompt template. To test these explanations we first measured responses at six distances, then changed the feature masks and measured the local derivatives directly. We also compared the learned dictionary with a dense predictor fitted to native changes and with native MLP neurons, selected to match the average count of active TC features.

\section{Measuring the response of the recipient}\label{sec:setup}
For intervention coordinate $z$, let $f(z)$ denote the output of the native MLP branch and $T(z)$ the public transcoder. Write $d=z_d-z$ for the donor displacement and $\delta=cd$ for the applied change. For each recipient, let $g(v)$ be its final two-token logit margin after injecting $f(z)+v$ at that branch. The downstream model and all other positions execute normally. Three candidate branch changes and their readout are
\begin{gather}
v_N(c)=f(z+\delta)-f(z),\quad 
v_T(c)=T(z+\delta)-T(z),\quad 
v_J(c)=J_f(z)\delta,\label{eq:maps}\\
m_i(v)=g_i(v)-g_i(0),\quad 
\epsilon(v)=\left[\frac{\sum_i(m_i(v)-m_i(v_N))^2}{\sum_i m_i(v_N)^2}\right]^{1/2}.\label{eq:rms}
\end{gather}
The target is the effect of this branch edit in the \emph{recipient}. The donor's own final margin can differ for other reasons. With a transcoder injection the branch equals $T(z+\delta)+f(z)-T(z)$, which holds the recipient's reconstruction error fixed. This is the single-layer counterpart of a frozen error node in a replacement model~\cite{ameisen2025,marks2024sfc}. Equation~\eqref{eq:rms} weights records by squared logit units before taking the ratio. An error of 0.1 means the RMS prediction error is one tenth of the RMS native effect.

\begin{table}[htbp]\centering\small\setlength{\tabcolsep}{3.5pt}
\caption{Grid construction. Each example gives one frame. Margin orientation stays fixed when donor and recipient exchange roles. FIT and TEST refer to lexical splits.}\label{tab:templates}
\begin{tabular}{@{}p{.115\linewidth} p{.404\linewidth} p{.265\linewidth}r@{}}\toprule
Task & Example of the contrast & Positive minus negative logit & Blocks FIT/TEST\\\midrule
Pronoun & Ivor/Chelsey was tired after the long trip, so & she minus he & 32/64\\
Capital & The capital of France/Germany is & capital of first block country minus capital of second & 32/64\\
Agreement (SVA) & The key/keys that the cabinets/cabinet can see & is minus are & 16/32\\
Indirect object (IOI) & When John and Mary went to the store, Mary/John gave a drink to & first block name minus second & 16/32\\\bottomrule
\end{tabular}
\end{table}

Each cell combines one model, layer and readout. Two directions per contrast and multiple frames or attractors yield 128 FIT and 256 TEST records per cell. IOI follows the name-repetition task of Wang et al.~\cite{wang2023ioi}. For Capital and IOI a consistent reversal of both predicted and target margins on a record leaves its squared error invariant. Lexical items are split between FIT and TEST before pairing. Within a split, distinct country pairs can share a country and subject-noun blocks can share attractors. Paired 95\% intervals resample complete blocks (2,000--4,999 draws across the analyses). They preserve within-block dependence and only approximate lexical-item sampling uncertainty where blocks overlap. The models, tasks and nearby layers also recur across cells. Cell counts throughout refer to the observed design.

The primary grid accrued in two stages. Twenty fixed-layer Gemma cells yielded six that met the native accuracy and signal criteria (unedited accuracy at least 0.80 and median absolute margin change at least 0.5 logit at $c=1$). The other fourteen missed the TEST signal threshold. After those results, a protocol amendment added eight Llama and Qwen model--task pairs. For each pair the layer with the largest median absolute native FIT effect was selected from four candidates before its TEST measurement; six passed, and two failed FIT accuracy or signal criteria. The two stages yielded 12 qualified cells out of 28.

For neighboring layers, the protocol screened previously unused layers by native FIT responses for 20 model--task pairs. Twelve pairs supplied an eligible best layer and eight supplied none. A prespecified rule added six eligible second layers before TEST. Of the 18 selected cells, 17 qualified on TEST, giving 17 of 26 design entries when the eight untestable pairs are included. This panel reuses the primary grid's lexical records: the layers are new, and the prompts for a given model and task are shared. Model-specific coordinates, reconstruction checks and precision are in Appendix~\ref{app:operators}. The deeper diagnostics deliberately include four strong endpoint cells (one each from Gemma-3-270M, Gemma-2-2B, Llama-3.2-1B and Qwen3-0.6B) and a failure (Llama-3.2-1B L11 SVA). These five cells test possible explanations within observed outcomes. Their frequencies cannot estimate prevalence.

\input{grid}
\input{mechanisms}
\input{baselines}
\input{discussion}
\clearpage\appendix
\input{appendix}
\FloatBarrier
{\small\bibliographystyle{plainurl}\bibliography{references}}
\end{document}

%% file: grid.tex
\section{Where the ranking changes}\label{sec:grid}
\begin{figure}[htbp]\centering\includegraphics[width=.94\linewidth]{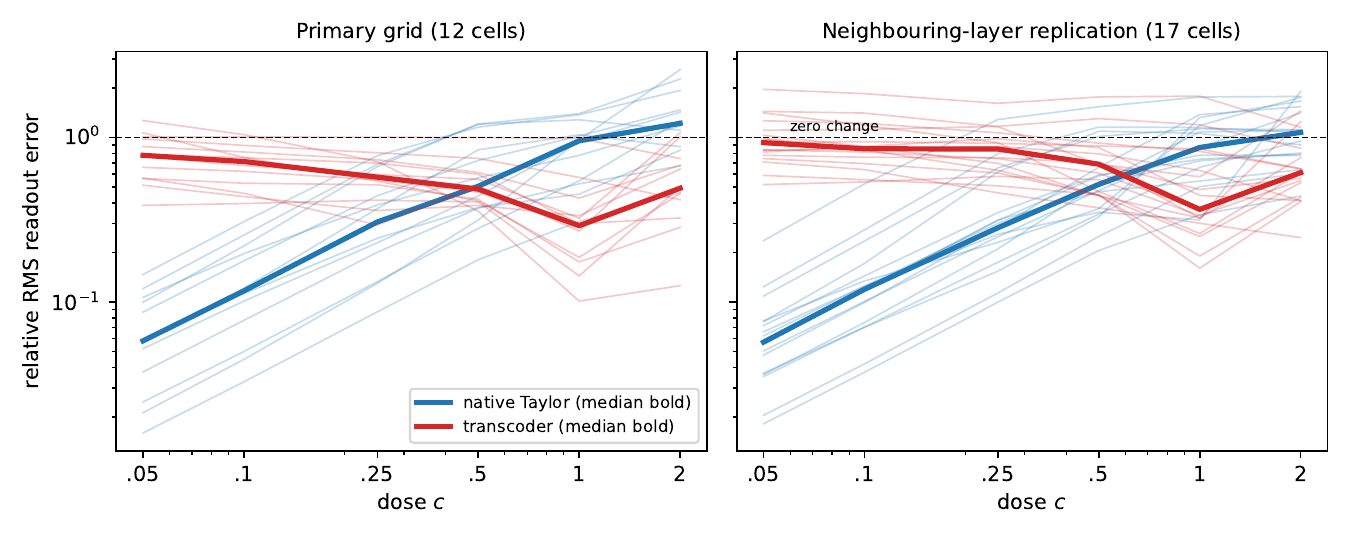}
\caption{The response across doses. Each thin curve follows a single qualified FP32 cell. Thick curves show the median cell error at each dose. The horizontal reference predicts zero change. Dose 1 reaches the donor and dose 2 extrapolates beyond it.}\label{fig:cells}
\end{figure}

At 5\% dose Taylor had lower error than the transcoder in every qualified cell, 12 primary and 17 replication. At the donor endpoint the transcoder had the lower error in 11/12 and 14/17 (Figure~\ref{fig:cells}). The one primary cell where Taylor stayed ahead was Qwen3 L22 IOI (transcoder 0.987, Taylor 0.308). The three replication exceptions were all in Llama: L11 pronoun, L11 SVA and L15 pronoun. Cells that failed to qualify had too little baseline accuracy or native effect for this comparison, and we do not count them as losses.

\begin{table}[htbp]\centering\small
\caption{Six-dose trajectory. Counts compare TC and native Taylor inside each cell. Medians summarize each method separately across the 29 cells.}\label{tab:trajectory}
\begin{tabular}{@{}lrrrrrr@{}}\toprule
Fraction of donor displacement & .05 & .10 & .25 & .50 & 1 & 2\\\midrule
TC lower, primary (of 12) & 0&0&3&6&11&11\\
TC lower, neighboring layers (of 17) & 0&0&1&7&14&16\\
TC lower, combined (of 29) & 0&0&4&13&25&27\\
Median Taylor error & .057&.119&.282&.519&.942&1.107\\
Median TC error & .840&.816&.714&.556&.324&.565\\\bottomrule
\end{tabular}
\end{table}
In the primary panel the two medians cross between 0.25 and 0.5, where they reach 0.505 (Taylor) and 0.486 (TC). In the replication panel and across both panels they cross between 0.5 and 1 (Table~\ref{tab:trajectory}). There is no common transition dose established for individual cells. Although TC wins more comparisons at dose 2, its own pooled median error rises from 0.324 to 0.565.

A stricter within-cell criterion requires three paired intervals below zero: Taylor minus TC at 0.05, TC minus Taylor at 1, and TC minus zero at 1. Eleven primary cells and twelve replication cells satisfy all three (23/29). Appendix Tables~\ref{tab:matrix} and~\ref{tab:replication} retain the per-cell results. The replication's preregistered majority criterion left the strict reversal unresolved (12/17, 12/26 planned). A separate per-dose selector trained on each cell's FIT records beat all fixed methods in 16/17 cells, whereas a single rule transferred from the primary panel (Taylor through 0.25, TC from 0.5) beat the best fixed method in only 12/17. TC beat Taylor, zero and ridge jointly at full dose in 7/17. The last two majority verdicts were also unresolved. That a native derivative wins near zero is expected for a smooth native map. The measurements supply the size of the surrogate error and the distance at which the surrogate takes the lead, and they identify the cells where it never does by the donor endpoint.

\paragraph{Native path integration.}
Four midpoint evaluations of its Jacobian along the edit path (IG4, Appendix~\ref{app:operators}) beat TC at full dose in every measured primary cell (6/6) and replication cell (17/17), with paired intervals below zero. Errors range from 0.002 to 0.032. The corresponding TC/IG4 ratios are 25--449 and 15--164, respectively (Appendix Tables~\ref{tab:ig4} and~\ref{tab:replication}). The comparison shows what accuracy repeated access to the native derivative buys. Path integration gives no decomposition, which a sparse transcoder does.

\paragraph{A supervised linear map.}
We fitted ridge maps from input changes to native \emph{vector} changes separately by dose and template on FIT ($\lambda=0.01$). At full dose ridge beats TC in 4/12 primary and 9/17 replication cells, including all eight replication pronoun and agreement cells. TC beats ridge in 12/13 capital cells. The exception, Gemma-2 L24, yields 0.823 versus 0.800. A pooled refit with four-fold FIT cross-validation changes small- and full-dose errors by at most about 0.025 relative to its own fixed-penalty fit. For Gemma-3-270M at 0.05 the pooled errors are 1.638 and 1.664 and the original per-template error is 1.566. Regularization alone does little to repair the pooled predictor there (Appendix Table~\ref{tab:ridge-cv}).

%% file: mechanisms.tex
\section{How a dictionary reaches the donor endpoint}\label{sec:mechanism}
The strongest endpoint result in the primary grid is the Gemma-3-270M pronoun cell, and we used its dedicated 256-block evaluation to check two easy explanations (Appendix Table~\ref{tab:single-270m}). Predicting the mean FIT effect for the appropriate class and frame gives relative error 0.577, against 0.101 for TC. When the input edit is restricted to the FIT class-mean direction, so that the endpoint no longer coincides with the donor, the error is 0.111. The dose ordering in this cell is the same whether the edit is interpolated before or after pre-feedforward normalization (Appendix Table~\ref{tab:edit-path}). With the recipient feature mask frozen through the full donor displacement the error is 1.084. The gap to the unrestricted TC comes from changes in the mask, and we asked which of them account for it.

We tested this post hoc on 32 TEST blocks of the same model and layer whose outcomes had already been exposed. This is not a fresh holdout. Three frames (\emph{so}, \emph{when}, transfer), two directions, two edit operators (full displacement or projection) and two doses (0.05, 1) yield 768 condition records. The test varies only membership in the endpoint feature mask. Write $a_{0k},a_{1k}$ for recipient and endpoint preactivations for feature $k$, $m_{jk}=\mathbf1[a_{jk}>\theta_k]$ for the membership, and $b_k=[a_{1k}]_+$ for the rectified endpoint amplitude. For a set $S$ of features allowed to switch we decode
\begin{equation}
h_k^{S}=b_k\left[m_{0k}+\mathbf1[k\in S](m_{1k}-m_{0k})\right].
\label{eq:switch}
\end{equation}
Continuously active features take their endpoint amplitude under every choice of $S$. A feature outside $S$ retains its recipient membership. The original decoded recipient contribution is subtracted before injection as in Eq.~\eqref{eq:maps}. We select the 32 largest FIT scores $\mathbb E_{\rm FIT}|b_k(m_{1k}-m_{0k})|\,\|w_{{\rm dec},k}\|_2$ at full dose, using only the feature's switching contribution and its decoder norm.

\begin{table}[htbp]\centering\small
\caption{Effect of restricting mask changes in Gemma-3-270M L15, post hoc on TEST blocks with previously exposed outcomes. Full displacement, dose 1. Readout MSE in squared logits. The first row includes the third frame. The second row uses only the two main frames.}\label{tab:switch}
\begin{tabular}{@{}lrrrrr@{}}\toprule
Frames & Records & Only selected & Unrestricted TC & Except selected & Mean selected switches\\\midrule
All three &192&0.1046&0.1115&8.9329&8.3125\\
\emph{so} and \emph{when} &128&0.1006&0.1121&11.5263&10.2656\\\bottomrule
\end{tabular}
\end{table}
On these records, allowing only the selected mask changes reproduces the unrestricted endpoint error, and blocking them raises the MSE by nearly two orders of magnitude (Table~\ref{tab:switch}). Equal set size is a weak control for switch magnitude here: a random set of 32 features outside the selection averages 0.021 actual switches per context at this dose. We also ran a fixed-norm direction test on 32 fresh name pairs. The selected direction increased the MSE more than the mean of five overlapping controls did, by 0.198 squared logits across 128 \emph{so}/\emph{when} contexts. That test changes a residual direction and does not repeat the mask intervention, and only 12 of 64 object-pronoun contexts qualified, which limits transfer to that readout. Equation~\eqref{eq:switch} isolates the incremental contribution of mask membership conditional on endpoint amplitudes. It does not identify a native causal circuit.

\section{What the same transcoders predict locally}\label{sec:jacobian}
To test local behavior directly, we replace the finite TC difference by its derivative with the recipient mask held fixed. For an encoder $E$, decoder $D$, optional skip map $W_s$, and recipient mask $m_0$, the local prediction is
\begin{equation}
j_T=\big[(\tilde\delta E)\odot m_0\big]D+\tilde\delta W_s .
\end{equation}
Here $\tilde\delta$ includes any fixed input gain used by the transcoder. A finite ReLU map is continuous at a mask change but its slope can change. A JumpReLU gate at positive threshold $\theta_k$ can also jump by $\theta_k w_{{\rm dec},k}$. The fixed-mask derivative removes mask changes. We compare $m(j_T)$ with $m(j_N)$, where $j_N=J_f(z)\delta$, so the reference in this diagnostic is the native \emph{derivative} read through the exact nonlinear remainder. A separate native nonlinearity check compares $m(j_N)$ with $m(v_N)$.

We use two types of perturbation at $c=0.01$. The first follows the donor (256 edits per cell). The second follows each of the four most active features' unit encoder directions and matches the length of its recipient's donor edit, giving 1,024 perturbations grouped in the same 256 records. On dense edits the median $\|\delta\|/\|z\|$ is 0.0038--0.0057 across cells. An FP32 finite-difference implementation check at step $10^{-4}$ gives relative error 0.0039--0.0053. The native Taylor error at dose 0.01 is 0.004--0.025 across the two types of perturbation.

\begin{figure}[htbp]\centering\includegraphics[width=\linewidth]{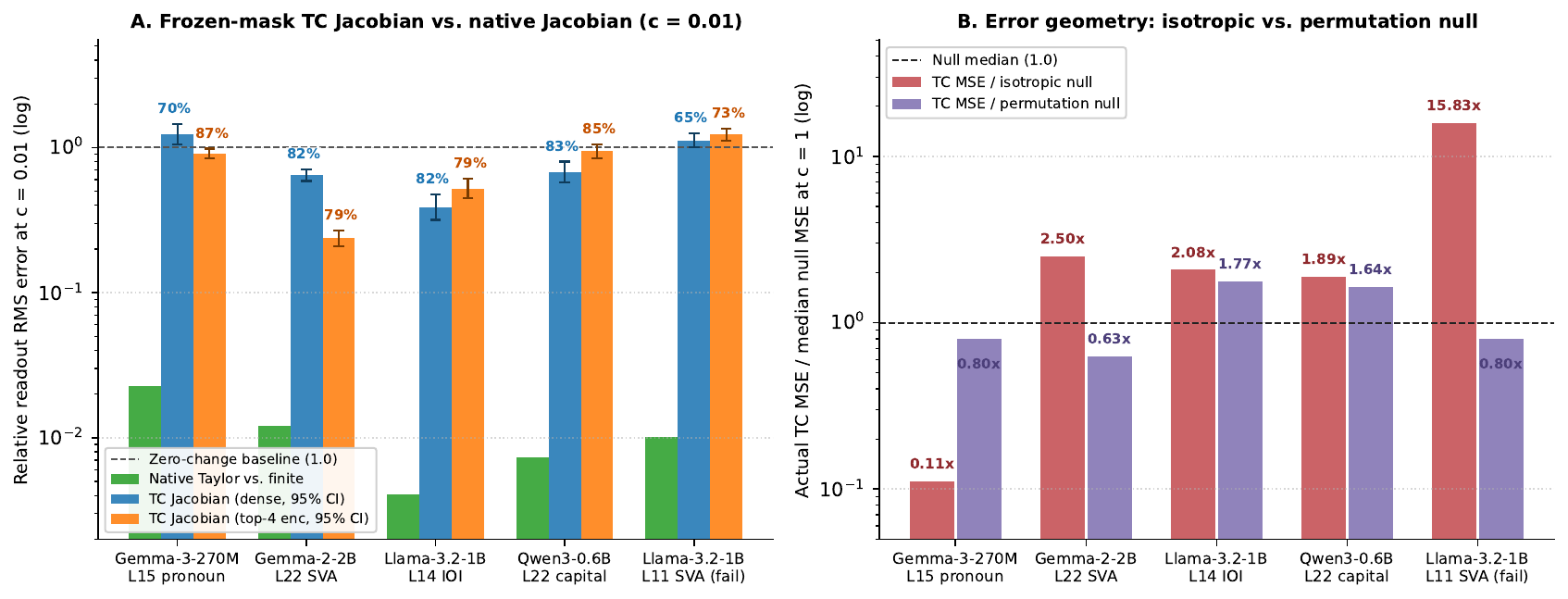}
\caption{Two comparisons on the same five selected cells. Left, local readout errors for dense and active-feature input directions. Percentages give sign agreement with the native derivative. Right, full-patch readout MSE divided by median null MSE on fixed records, for norm-matched isotropic directions and permuted empirical errors (Section~\ref{sec:geometry}).}\label{fig:diagnostic}
\end{figure}

To distinguish a constant scale error from remaining behavioral error, stack each method's signed readout changes across records into vectors $t=m(j_T)$ and $n=m(j_N)$. We report their Pearson $r$ and distinguish the two through-origin regressions:
\[
\hat\beta=\frac{t^\top n}{n^\top n}\quad(t\text{ on }n),
\qquad \hat\alpha=\frac{t^\top n}{t^\top t}\quad(n\text{ on }t).
\]
The reported slope $\hat\beta$ describes the scale of the TC response relative to native. The multiplier $\hat\alpha$ minimizes $\|\alpha t-n\|/\|n\|$ on the scored outcomes. The resulting residual is a descriptive lower bound for global recalibration. For 270M on the four active directions the slope is 1.357 and the optimal multiplier is 0.536. Independently, measure $\cos_v$ between $j_T$ and $j_N$ in MLP output space on each record. The perpendicular component relative to $\|j_N\|$ equals $(\|j_T\|/\|j_N\|)\sin\theta$. It depends on both scale and angle, whereas $\cos_v$ measures angle alone.

\begin{table}[!htbp]\centering\caption{Local readout and vector geometry at dose 0.01, with native Taylor as the reference for TC. Native nonlinearity (Nat.\ lin.) compares native Taylor with the finite native response for the matching edit family. $\hat\beta$ regresses TC on native. Opt-$\alpha$ gives the minimum relative RMS after rescaling TC to native, with block intervals. Cosines are medians over individual output vectors.}\label{tab:jacobian-multi}{\scriptsize\setlength{\tabcolsep}{2.0pt}\input{tables/jacobian-multi}}\end{table}

\paragraph{Dense donor displacements.}
Raw readout errors range from 0.388 to 1.232, Pearson correlations from 0.447 to 0.930, and sign agreement from 65.2\% to 82.8\%. Even the best scalar leaves residuals from 0.365 to 0.900. The clearest dissociation occurs in the 270M pronoun cell: alongside its 0.101 full-patch error, the dense derivative has $r=0.449$ and a rescaled error of 0.900. Median output-vector cosines span 0.535--0.815.

\paragraph{Directions associated with active features.}
Moving along the selected encoders yields 72.7--86.8\% sign agreement, reaching 95.3--98.0\% on the larger-magnitude half in the 270M and Qwen cells. The best scalar leaves errors from 0.236 (Gemma-2 SVA, $r=0.970$) to 0.733 (Llama L11 SVA, $r=0.669$). The other three residuals are 0.511--0.535. The slope exceeds one in three cells and falls below one in two. In 270M and Qwen, rescaling cuts raw errors from 0.903 and 0.946 to 0.522 and 0.535. Four cells have lower rescaled errors on encoder directions than on dense edits; Llama IOI is the exception. Median encoder-direction output cosines of 0.698--0.893 correspond to angles of roughly $27^\circ$--$46^\circ$. Relative perpendicular components extend from 0.492 to 1.323. Because downstream sensitivity varies by direction, these angles alone cannot apportion the behavioral residual between angular and scale errors.

\paragraph{Removing switches at small dose.}
The dense fixed-mask readout error against the native derivative moves by at most 0.012 within a cell across $c=0.005,0.01,0.02,0.05$. Scored instead against the \emph{finite native effect} at 0.01, the finite TC difference has markedly higher aggregate error than its frozen-mask derivative in the two JumpReLU Gemma cells (1.473 vs.\ 1.214 in 270M and 2.263 vs.\ 0.644 in Gemma-2). In the three ReLU cells freezing the mask changes this aggregate error by at most 0.011. Two predictions can sit at similar distances from a target and still be far from each other, so these aggregate comparisons leave open how much the predictions differ record by record. Gate type also coincides with model family and transcoder release in this small selection.

%% file: tables/jacobian-multi.tex
\begin{tabular}{@{}lrrrrrrrrrrrr@{}}
\toprule
 & \multicolumn{6}{c}{Dense donor edits} & \multicolumn{6}{c}{Top-$4$ active encoder directions} \\
\cmidrule(lr){2-7}\cmidrule(lr){8-13}
Cell & \shortstack{Nat.\\lin.} & \shortstack{Raw\\RMS} & $r$ & $\hat{\beta}$ & \shortstack{Opt-$\alpha$ RMS\\{[95\% CI]}} & $\cos_v$ & \shortstack{Nat.\\lin.} & \shortstack{Raw\\RMS} & $r$ & $\hat{\beta}$ & \shortstack{Opt-$\alpha$ RMS\\{[95\% CI]}} & $\cos_v$ \\
\midrule
Gemma-3-270M L15 pron. & 0.023 & 1.232 & 0.449 & 0.56 & 0.900 [0.839, 0.948] & 0.815 & 0.012 & 0.903 & 0.853 & 1.36 & 0.522 [0.502, 0.540] & 0.698 \\
Gemma-2-2B L22 SVA & 0.012 & 0.646 & 0.814 & 0.85 & 0.595 [0.542, 0.644] & 0.535 & 0.025 & 0.236 & 0.970 & 0.93 & 0.236 [0.209, 0.264] & 0.868 \\
Llama-3.2-1B L14 IOI & 0.004 & 0.388 & 0.930 & 0.74 & 0.365 [0.297, 0.451] & 0.765 & 0.012 & 0.519 & 0.859 & 0.81 & 0.511 [0.441, 0.594] & 0.719 \\
Qwen3-0.6B L22 cap. & 0.007 & 0.677 & 0.842 & 1.05 & 0.542 [0.465, 0.623] & 0.692 & 0.015 & 0.946 & 0.847 & 1.37 & 0.535 [0.494, 0.575] & 0.893 \\
Llama-3.2-1B L11 SVA & 0.010 & 1.119 & 0.447 & 0.58 & 0.873 [0.819, 0.921] & 0.702 & 0.024 & 1.230 & 0.669 & 1.13 & 0.733 [0.676, 0.782] & 0.783 \\
\bottomrule
\end{tabular}

%% file: baselines.tex
\section{Which output errors matter to the recipient?}\label{sec:geometry}
At the donor endpoint, the predictor with the smaller error in the MLP output vector need not have the smaller error in the exact readout. In the dedicated 270M sample ridge has lower vector RMS than TC (740.5 vs.\ 873.4) and higher relative readout RMS (0.2805 vs.\ 0.1011). On the diagnostic TEST records of this cell the relative vector errors are 0.451 for pooled ridge and 0.570 for TC. The Llama L11 SVA failure cell shows the opposite pattern, with TC lower than pooled ridge in relative vector error (0.592 vs.\ 0.792) and higher in readout error (1.194 vs.\ 0.431). In the other three diagnostic cells the two metrics agree on the ordering. Across the five diagnostic cells the TC relative vector error at $c=1$ is 0.56--0.74.

We made a separate comparison on 64 blocks with an affine-skip 270M transcoder. Both releases have nominal $L_0=60$; the no-skip model averages 36 active features on the diagnostic TEST prompts. The skip variant (text FVU 0.15) has lower vector MSE at every dose, for example 6,864 vs.\ 10,722 at 0.05 and 614,802 vs.\ 801,231 at 1. Its readout errors are higher at every dose up to 1: 1.546 vs.\ 1.371 at 0.05 (paired difference interval 0.092--0.259) and 0.119 vs.\ 0.094 at 1 (0.012--0.040). At dose 2 the skip variant is lower (0.115 vs.\ 0.129, no paired interval computed).

\paragraph{Comparisons at equal vector norm.}
Given the actual TC error $e_i=v_{T,i}-v_{N,i}$, insert $v_{N,i}+\|e_i\|u_i$ into recipient $i$. For the isotropic reference, $u_i$ is a random unit vector. For the permutation reference, it is the unit direction of another record's TC error under a cross-record permutation. The first breaks both corpus-level anisotropy and record-specific alignment. The second keeps the empirical set of directions while changing its assignment to recipients. Figure~\ref{fig:diagnostic} (right) compares actual readout MSE with the median over 32 isotropic draws or 64 permutations.

In 270M the actual MSE is 0.11 times the isotropic reference and 0.80 times the permutation reference (the isotropic null MSE is 1.080, against 0.149 under permutation). In the other four cells the isotropic ratio exceeds one, reaching 15.83 in Llama L11 SVA (2.50, 2.08 and 1.89 in Gemma-2 SVA, Llama IOI and Qwen capital). With permuted TC errors those cells yield ratios of 0.80, 0.63, 1.77 and 1.64, respectively. The very low isotropic ratio in 270M is a poor guide to the sign of this comparison in the other cells. Every observed MSE lies outside the corresponding range of simulated null MSEs in the indicated direction, but those ranks measure only Monte Carlo spread conditional on the records. We did not estimate lexical sampling intervals or covariance-matched nulls.

\section{Matching gated feature counts to native neuron counts}\label{sec:sparsity}
To compare the whole released predictor with native neurons at matched counts, we retain $K$ native coordinates per endpoint, where $K$ is the rounded mean number of active gated TC features on TEST (10--45). Both Llama diagnostic transcoders also propagate the input change through a dense $2{,}048\times2{,}048$ learned skip map, in the transposed convention selected on FIT (reconstruction by artifact and layer in Appendix Table~\ref{tab:fvu}). The Qwen artifact has no such map. The count excludes the dense skip and does not equate computational cost. Since the two endpoint supports can differ, their union in the predicted change is not constrained to contain $K$ coordinates. The comparison evaluates the whole released transcoder at its observed feature activity; it does not isolate the gated dictionary's contribution. For post-gating hidden state $h$ before the down projection $W$, define $Q_K(v)$ to keep the $K$ entries with largest $|v_j|\|W_{:j}\|_2$. With a constant center $a$, approximate the hidden state by $H_a(x)=a+Q_K(h(x)-a)$. Using the native post-MLP operator $P$, the predicted branch change is
\begin{equation}
P(WH_a(z+d))-P(WH_a(z)).
\end{equation}
In Llama and Qwen $P$ is the identity and the center directly affects support selection. In Gemma $P$ includes post-feedforward RMSNorm, so the center also enters the normalization.

We compare three choices of $a$. The first is zero. The second is the mean final-token hidden state on 64 hand-written English sentences spanning unrelated topics, all ending in a period. This supplies a task-independent background, with much less text than a pretrained TC has seen. The task prompts stop in mid-sentence, so this center describes the state at a sentence-final period more than text in general, and part of its effect may come from that mismatch. We did not recompute it on ordinary mid-sentence tokens. The third uses the FIT task distribution. For this third center the implementation averages the two endpoint means. If $x_i$ ranges over FIT recipients, their donors are the same multiset in a different order because every contrast occurs in both directions. For any deterministic hidden representation,
\begin{equation}
a_{\rm FIT}=\tfrac12\left[\tfrac1n\sum_i h(x_i)+\tfrac1n\sum_i h(x_{d,i})\right]
=\tfrac1n\sum_i h(x_i).\label{eq:center}
\end{equation}
No label, pairing or edit direction is required. Reassigning donors within this pool leaves the same constant. A test of which property of the task distribution helps would require changing the sampling distribution, for instance by varying the frames or entities used to estimate the center.

The fourth comparator uses information from the individual TEST edit. It sparsifies the true native hidden change $\Delta h=h(z+d)-h(z)$, retains the dense recipient state, and predicts $P(W[h(z)+Q_K(\Delta h)])-P(Wh(z))$. This oracle establishes what selected coordinates can carry when their individual changes are available.

\begin{figure}[htbp]\centering\includegraphics[width=.98\linewidth]{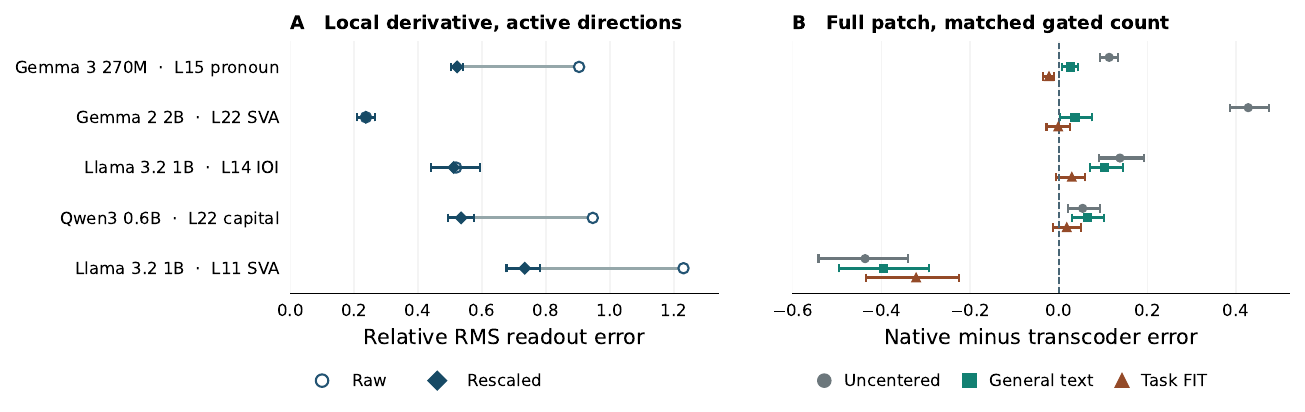}
\caption{Five diagnostic cells in the same row order. Left, error on active encoder directions before and after the best global scalar recalibration. Right, native minus transcoder error at the matched gated-feature count for three endpoint baselines, with paired block intervals. Positive values favor TC (Table~\ref{tab:sparsity}).}\label{fig:centers}
\end{figure}

Against zero-centered native neurons TC wins in all four selected success cells (relative-error ratios of 1.2--3.3) and loses in the failure cell. Estimating the general-text center substantially improves native error in both Gemma cells. TC still wins in all four selected successes, but two of the margins are small: the lower interval bounds are +0.008 in 270M and +0.004 in Gemma-2, and the 30 paired intervals of Tables~\ref{tab:sparsity} and~\ref{tab:twol0} carry no multiplicity correction. Task-FIT centering reverses the verdict in one cell: native neurons beat TC in the 270M pronoun cell (0.079 vs.\ 0.101). They also beat it in the Llama L11 SVA failure cell (0.872 vs.\ 1.194), but there they win under every center (0.757 and 0.798 for the other two). The other three paired intervals contain zero. This gain is available from the unlabelled task inputs in Eq.~\eqref{eq:center}. With the oracle, native point errors are lower in four cells; the exception is Llama IOI (0.148 vs.\ 0.144). Its marginal intervals cannot substitute for paired tests against TC.

\begin{table}[!htbp]\centering\caption{Endpoint readout error with $K=L_0$ retained native coordinates per endpoint. The TC column includes any learned skip map. Square brackets give paired 95\% intervals for native baseline minus TC. Bold native entries have intervals wholly below zero. Parentheses in the oracle column give its own marginal interval.}\label{tab:sparsity}{\scriptsize\setlength{\tabcolsep}{1.8pt}\input{tables/sparsity}}\end{table}

With the native budget doubled to $2K$, TC stays ahead of the general-text baseline only in Llama IOI among the four success cells; the other three comparisons are unresolved. With task-FIT centering the native baseline wins in four of all five cells at $2K$ (Appendix Table~\ref{tab:twol0}). Both the hidden-state background and the number of retained coordinates change the outcome when a dictionary is compared quantitatively with native neurons. The comparison is also asymmetric. The task-FIT native baseline receives a center from the task distribution and the transcoder receives no task-specific adjustment, while in the two Llama cells the transcoder carries the dense skip map that $K$ does not count.

%% file: tables/sparsity.tex
\begin{tabular}{@{}lrrrrrr@{}}
\toprule
Cell & $L_0$ & \shortstack{Public\\TC} & \shortstack{1. Uncentered\\$\text{Top-}L_0(h)$} & \shortstack{2. Gen-text centered\\$\text{Top-}L_0(h-\bar{h}_{\mathrm{gen}})$} & \shortstack{3. Task-FIT mean\\$\text{Top-}L_0(h-\bar{h}_{\mathrm{FIT}})$} & \shortstack{4. Oracle\\$\text{Top-}L_0(\Delta h)$} \\
\midrule
Gemma-3-270M L15 pron. & 36 & 0.101 & 0.215 [$+0.094,+0.133$] & 0.127 [$+0.008,+0.043$] & \textbf{0.079} [$-0.036,-0.011$] & 0.057 (0.051, 0.064) \\
Gemma-2-2B L22 SVA & 45 & 0.187 & 0.614 [$+0.386,+0.474$] & 0.223 [$+0.004,+0.075$] & 0.185 [$-0.028,+0.024$] & 0.168 (0.112, 0.222) \\
Llama-3.2-1B L14 IOI & 19 & 0.144 & 0.282 [$+0.091,+0.193$] & 0.246 [$+0.070,+0.145$] & 0.173 [$-0.006,+0.060$] & 0.148 (0.124, 0.184) \\
Qwen3-0.6B L22 cap. & 10 & 0.283 & 0.337 [$+0.021,+0.093$] & 0.348 [$+0.030,+0.103$] & 0.301 [$-0.013,+0.051$] & 0.265 (0.232, 0.306) \\
Llama-3.2-1B L11 SVA (fail) & 28 & 1.194 & \textbf{0.757} [$-0.542,-0.341$] & \textbf{0.798} [$-0.495,-0.293$] & \textbf{0.872} [$-0.434,-0.226$] & 0.622 (0.547, 0.698) \\
\bottomrule
\end{tabular}

%% file: discussion.tex
\section{When the native reference runs in BF16}\label{sec:precision}
The native reference of the larger models uses different arithmetic from the grid above, so we report them separately. We screened three Gemma~3 checkpoints (4B, 12B, 27B) on FIT. Four cells passed and three of them retained sufficient signal on TEST (Appendix Tables~\ref{tab:larger-fit} and~\ref{tab:larger-gemma}). At full dose TC wins against native Taylor in 12B SVA (0.392 vs.\ 0.772) and in 27B capital (0.196 vs.\ 1.016). In 4B SVA Taylor wins (0.272 vs.\ 0.354).

At 0.05 native Taylor itself looks unusually inaccurate in these models. To measure how much error the arithmetic can introduce, we computed the \emph{exact} local branch difference in FP32 on the realized BF16 input step and passed it through the same BF16 recipient suffix. This reference still has errors of 0.274, 0.626 and 0.935 against the native BF16 changes (Table~\ref{tab:gemma-precision}). The native effects themselves are small, 0.029--0.064 logit RMS. In 27B Taylor happens to lie closer to the native BF16 response than the exact FP32 calculation does, by 0.00502 logit in absolute RMS, and the paired interval excludes zero.

\begin{table}[!htbp]\centering\caption{Numerical reference at dose 0.05. All predictor columns give relative RMS against the BF16 native response. The final column is a paired difference in absolute RMS in logits.}\label{tab:gemma-precision}{\small\setlength{\tabcolsep}{4pt}\input{tables/gemma-precision}}\end{table}
The FP32/BF16 discrepancy is of the same order as the small-dose derivative errors we observed. The TC errors in 4B and 12B are appreciably higher still; in 27B these comparisons cannot easily separate surrogate error from precision effects. The discrepancy is an empirical reference and not a mathematical lower bound on a predictor's error. We have three qualified cells and no BF16 arm on the same small models, so these data do not establish how local fidelity scales with parameter count.

\section{Relation to earlier measurements}
A sparse transcoder approximates a native MLP with a dictionary of features~\cite{dunefsky2024}, and with ReLU or JumpReLU gates the membership of a feature depends on the input~\cite{rajamanoharan2024,lieberum2024gemmascope,gemmascope2}. Circuit tracing makes a replacement model's computation tractable through local linear operations and frozen errors~\cite{ameisen2025,marks2024sfc}. Ameisen et al.\ discuss the dependence on intervention magnitude, and Lange et al.\ identify incentives for cross-layer training to learn unfaithful circuits~\cite{lange2026}. We isolate one native MLP branch at a time and leave the downstream nonlinear computation intact.

Shabalin and Piotrowski compare sparsified MLPs with transcoders directly and measure their first-order Jacobian disagreement~\cite{shabalin2026}. Jacobian objectives and analyses also occur in work on sparse representations and on toy-model faithfulness~\cite{farnik2025,olah2025toy,anthropic2025molt}. Earlier intervention studies had already demonstrated the value of integrating gradients along a path, and that patching estimates depend on method and metric~\cite{sundararajan2017,syed2023,kramaratp,hanna2024,zhangnanda,heimersheimpatch,zhangwang2026}; Li studies how threshold crossings affect finite interventions~\cite{li2026margin}. Our addition is empirical. Within one artifact we compare the native readout at multiple doses, the independently measured local derivative and the finite patch, and we add output angles, calibration and native-basis controls.

The closest graph-level tests have different targets from ours. Der et al.\ intervene along SAE decoder directions and find near-perfect sign agreement for the highest-weight feature-to-feature edges~\cite{der2026turnavg}. Baz\'an S\'anchez extrapolates partial source-feature ablations to full ablations and measures target-feature preactivations in transcoder replacement systems~\cite{bazanmid}. Our direction probes move \emph{inputs} along encoder vectors and measure a native \emph{logit margin}. We observed that large native margin changes often have the correct sign, which is compatible with several possible edge structures; edge signs, topology and error accumulation in multilayer graphs remain open.

Prior SAE work showed why reconstruction error needs a downstream measure~\cite{gurnee2024,braun2024} and why equal-norm noise can be a poor behavioral reference~\cite{heimersheim2024plateaus,leeheimersheim2024}. A predictable component can also survive in the residual~\cite{engels2024}. The transcoders here predict \emph{changes} between two states. On that target the two nulls switch order across cells, and two native/surrogate comparisons rank differently by vector error and by readout.

\section{Scope and implications}
A full patch asks a well-defined behavioral question, and in 25 of the 29 qualified small-model cells a transcoder answered it more accurately than one native derivative did. One derivative is a weak comparator at the endpoint. Its median error there is 0.942, close to the no-change prediction (Table~\ref{tab:trajectory}). IG4, with four native Jacobian evaluations along the path, had lower error than the transcoder in every cell where we measured it (6/6 primary and 17/17 replication). A ridge map fitted on 32--64 FIT records per template had lower error in 13 of 29. In two cells, Llama L11 SVA and L15 pronoun, the transcoder was worse than predicting no change.

The local tests show how little endpoint accuracy says about an attribution built from a frozen mask. The 270M artifact follows full patches closely and still leaves a large rescaled local error on dense donor directions. In that cell the full-dose readout changes strongly with which features are allowed to switch, endpoint amplitudes held fixed. Local fidelity also varies substantially between artifacts that succeed at the endpoint: Gemma-2 is one of them, and its correlation on active encoder directions is 0.970.

All of these comparisons use final-token edits and synthetic two-token readouts. Repeated trials share lexical material. We chose the five diagnostic cells after seeing which cells succeeded and which failed, and the mask ablation and the affine-skip comparison each cover one layer and task. We did not estimate graph accuracy or interpret the semantics of individual features, and nothing here establishes which features a native model itself uses. A direct graph test would need actual source-to-target edges, measured at the intervention strength used to interpret them. In the present setting the most defensible use of a full patch is as evidence for that readout at that distance. Local readout fidelity, sparsity relative to native coordinates and transfer to new frames can each be measured separately.

\section*{Data, code and authorship}
The pinned public evidence archive contains the unit predictions, selected analysis outputs, experiment code and protocols used below. Appendix~\ref{app:archive} maps each analysis to its location, gives an offline verification route and documents the model-rerun requirements. Rafa\l{} Wrona is the author. AI assistants contributed to software, analysis support, literature search and manuscript drafting.

%% file: tables/gemma-precision.tex
\begin{tabular}{@{}lrrrrrl@{}}
\toprule
Cell & \shortstack{Native RMS\\(logits)} & \shortstack{Exact local\\FP32} & Taylor & IG4 & TC &
\shortstack{Taylor $-$ Exact FP32\\Absolute RMS [95\% CI]} \\
\midrule
4B L22 SVA & 0.06406 & 0.274 & 0.285 & 0.278 & 0.949 & $+0.00071\;[-0.00124,+0.00278]$ \\
12B L31 SVA & 0.02875 & 0.626 & 0.621 & 0.592 & 1.680 & $-0.00015\;[-0.00202,+0.00183]$ \\
27B L40 Capital & 0.04800 & 0.935 & 0.830 & 0.938 & 1.076 & $-0.00502\;[-0.00986,-0.00029]$ \\
\bottomrule
\end{tabular}

%% file: appendix.tex
\section{Layer coordinates and native references}\label{app:operators}
All edits change the terminal-token branch and hold its residual bypass fixed. For Gemma~3 (270M, 1B, 4B, 12B and 27B) and Gemma~2 (2B), $z$ is the output of pre-feedforward RMSNorm, and $f$ includes post-feedforward RMSNorm. Native Taylor differentiates through the latter. The sparse native baselines apply it to each reconstructed endpoint. The primary grid chooses the TC input gain convention by reconstruction on plain text (centered fraction of variance unexplained, FVU). The five-cell derivatives and controls compare mean squared reconstruction error on FIT \emph{task} states when choosing the convention; in all five cells this picked the same convention as the plain-text rule. Table~\ref{tab:fvu} lists the reconstruction of each small-model artifact and layer in the convention used. The Gemma~3 small models use width-16k medium JumpReLU Gemma Scope~2 artifacts. The larger checkpoints use width-16k plain JumpReLU Gemma Scope~2. Gemma~2 uses the width-16k Gemma Scope release~\cite{gemma3,gemmascope2,lieberum2024gemmascope}.

For Qwen3 we use \nolinkurl{Qwen/Qwen3-0.6B} (revision \texttt{c1899de}) and \nolinkurl{mwhanna/qwen3-0.6b-transcoders-lowl0} (\texttt{f28e526})~\cite{qwen3,hanna_qwen3_tc}. Here $z$ is the post-attention RMSNorm output and $f$ is the MLP. The public Llama transcoder \nolinkurl{mntss/transcoder-Llama-3.2-1B} reads the residual stream before RMSNorm~\cite{llama3,mntss_llama_tc}. For Llama our coordinate is that residual $r$, and the target evaluates $\mathrm{MLP}(\mathrm{RMSNorm}(r+c(r_d-r)))$. Four primary Llama cells first used a rescaled-residual adapter and were then rerun on the same records with this exact operator. The full-dose TC errors shift from 0.308, 0.339, 0.139 and 0.184 to 0.299, 0.334, 0.144 and 0.175, preserving strict reversals in all four. We use the exact reruns throughout the grids and five-cell diagnostics. The seven Llama replication cells were computed with the exact operator from the start and had no adapter stage. The separately marked IG4 comparison in Table~\ref{tab:ig4} retains the original adapter for Llama L14 IOI.

The path-integrated native predictor is $\tfrac14\sum_{j=0}^3 J_f(z+(j+1/2)\delta/4)\,\delta$. We read out the sum through the exact network, as for all other predictions. Small-model native calculations use FP32. For the larger checkpoints the native network uses BF16, with local predictors and target-logit calculations in FP32 on the realized step. Unmodified activation replay agreed with native logits within $10^{-5}$.

\begin{table}[!htbp]\centering\caption{Transcoder reconstruction in the loading convention actually used, from the stored FIT-stage records of the primary grid (top) and the replication (middle). Plain-text FVU is the centered fraction of variance unexplained over all non-BOS tokens of four short passages (95--101 tokens); Other is the rejected convention. Task-state FVU uses the 128 FIT final-token states of each qualified cell at that layer and is given as a range across those cells. Its centered version divides by the variance of native outputs across those states and exceeds one in seven of the 29 cells. $^{\ast}$ Transposed skip with gain kept; the two gain-removed variants give 6.83 and 8.26. n/r: not recorded. Per-layer values for the three larger checkpoints are not tabulated; their FIT gate required plain-text FVU of at most 0.50 (Appendix~\ref{app:larger}).}\label{tab:fvu}{\footnotesize\setlength{\tabcolsep}{4.5pt}\input{tables/fvu}}\end{table}

\section{Cell-level comparisons}\label{app:grid}
\begin{table}[!htbp]\centering\caption{Primary grid, 12 qualifying cells across the 20 fixed-layer Gemma entries and eight later Llama/Qwen model--task pairs. Signal is median absolute native margin change at full dose (logits). Other entries give relative readout RMS. Ridge is fitted by template and dose.}\label{tab:matrix}{\footnotesize\setlength{\tabcolsep}{6pt}\input{tables/matrix}}\end{table}
\begin{table}[!htbp]\centering\caption{Seventeen qualified neighboring-layer cells. Strict denotes a paired-interval win for Taylor over TC at 0.05, and for TC over Taylor and zero at 1. In every row the paired interval for IG4 minus TC at full dose lies below zero.}\label{tab:replication}{\footnotesize\setlength{\tabcolsep}{4.5pt}\input{tables/replication}}\end{table}
\begin{table}[!htbp]\centering\caption{Native path integration at full dose in six primary cells, comprising the strongest-reversal cell of each model and the Qwen IOI negative control. Ratio is TC/IG4. The last column gives the paired interval for IG4 minus TC. $^\ddagger$ Original Llama adapter (Appendix~\ref{app:operators}).}\label{tab:ig4}{\footnotesize\setlength{\tabcolsep}{5pt}\input{tables/ig4}}\end{table}

\FloatBarrier
\section{Single-cell, budget and ridge controls}\label{app:controls}
\begin{table}[!htbp]\centering\caption{Gemma-3-270M L15 pronoun cell on the dedicated 256-block sample (1,024 recipients, two main frames and two directions). Projected edits use the FIT class-mean direction. The class-template predictor gives the FIT mean effect for the same class and frame.}\label{tab:single-270m}{\small\input{tables/single-270m}}\end{table}
\begin{table}[!htbp]\centering\caption{Gemma-3-270M L15 on the same 1,024 contexts. Interpolate before or after pre-feedforward normalization. For $g=\epsilon_J-\epsilon_T$, the last column gives $g_{\rm pre}-g_{\rm post}$ and a paired block interval. The ordering is preserved under both paths.}\label{tab:edit-path}{\small\setlength{\tabcolsep}{5pt}\input{tables/edit-path}}\end{table}
\begin{table}[!htbp]\centering\caption{Five-cell pooled ridge control. Four lexical-block folds choose $\lambda$ between $10^{-2}$ and $10^5$ on FIT. Differences compare CV to the fixed penalty within the pooled estimator. Both train on 128 records and divide centered inputs by centered RMS.}\label{tab:ridge-cv}{\scriptsize\setlength{\tabcolsep}{4pt}\input{tables/ridge-cv}}\end{table}
The grid ridge instead fits each template separately (32 or 64 FIT records) and uses uncentered input RMS for scaling. The two fixed-penalty columns in the grid and the pooled control can then differ even at the same nominal penalty. The paired intervals in Table~\ref{tab:ridge-cv} compare like estimators.
\begin{table}[!htbp]\centering\caption{Full-dose readout errors with a doubled native budget. Square brackets give paired intervals for native baseline minus TC. For general-text centering in 270M the lower endpoint is $-1.4\times10^{-8}$ and the comparison is unresolved.}\label{tab:twol0}{\scriptsize\setlength{\tabcolsep}{4pt}\input{tables/twol0}}\end{table}

\FloatBarrier
\section{BF16 screening and full-dose intervals}\label{app:larger}
The FIT gates require unedited accuracy $\geq0.80$, median full-dose $|\Delta y|\geq0.5$ logit and centered plain-text FVU $\leq0.50$. Table~\ref{tab:larger-fit} reports the observed FIT signals for primary and, where needed, reserve layers. Table~\ref{tab:larger-gemma} retains the fourth FIT-qualified cell even though its signal fell below 0.5 on TEST.
\begin{table}[!htbp]\centering\caption{Larger Gemma~3 checkpoints, median FIT $|\Delta y|$ for primary/reserve layers. In task order capital, pronoun, SVA, IOI the layer pairs are 22/17, 29/22, 17/22, 29/17 in 4B; 31/24, 41/31, 24/31, 41/24 in 12B; and 40/31, 53/40, 31/40, 53/31 in 27B. Bold denotes a passing signal. A single value is a successful primary with no reserve needed.}\label{tab:larger-fit}{\small\input{tables/larger-fit}}\end{table}
\begin{table}[!htbp]\centering\caption{Larger-model TEST effects and paired differences of relative RMS (4,999 block resamples). Negative values favor the first named method. $^\dagger$ Below the TEST signal threshold.}\label{tab:larger-gemma}{\scriptsize\setlength{\tabcolsep}{3.5pt}\input{tables/larger-gemma}}\end{table}

\FloatBarrier
\section{Obtaining and checking the evidence}\label{app:archive}
Use the public repository \href{https://github.com/rafalwronapl/interp-transcoder-dose/tree/5a275dc29dc7eeb82fbf29810129f161de4c5acd}{\texttt{rafalwronapl/interp-transcoder-dose}} at the pinned commit
\begin{center}\texttt{5a275dc29dc7eeb82fbf29810129f161de4c5acd}\end{center}

\noindent Its README maps every table and figure to its result files and scripts.

\paragraph{Checks without models.} From the repository root, \texttt{python check\_public.py} reconstructs the six TC win counts and median errors from 174 unit files, each containing 256 native and predicted responses. \texttt{python verification\_v54/compute\_numbers.py} regenerates the grid, IG4, ridge, five-cell and affine values and should reproduce \nolinkurl{numbers_reference.json}, and \nolinkurl{verification_v54/fvu_table.py} rebuilds Table~\ref{tab:fvu}. Inside \texttt{v36}, \texttt{python verification/check\_v36\_gemma.py} checks the larger-checkpoint, exact32 and path tables, and \nolinkurl{verification/verify_natcmp17.py} the 17-cell native comparisons. These routes read deposited outputs. They do not reproduce model activations or draw a fresh bootstrap.

\paragraph{Model reruns.} All five-cell scripts and results are in \nolinkurl{v36/analysis/B_sec4_multi_20261129/}, where their relative imports resolve. Saved control JSONs make the resumable runners skip completed cells, so a fresh run needs a separate output directory. A rerun also needs the specified model and dictionary weights, a compatible PyTorch/Transformers environment and worker paths adapted to the local model cache. Raw activation caches, weights and some large intermediate fits are not in the archive.

For the mask ablation see the protocol, worker and reports under \nolinkurl{experiments/analysis__AB_five_experiments_20261103__B_mechanism}. The dedicated sample, fresh direction follow-up and affine control have separate records under \texttt{experiments/} and \nolinkurl{v36/analysis/ext_B_affine_20261120/}.

%% file: tables/fvu.tex
\begin{tabular}{@{}lllrrll@{}}
\toprule
 & & & \multicolumn{2}{c}{Plain-text FVU} & \multicolumn{2}{c}{FIT task-state FVU} \\
\cmidrule(lr){4-5}\cmidrule(lr){6-7}
Model & Layer & Convention used & Used & Other & Centered & Uncentered \\
\midrule
Llama-3.2-1B & L10 & transposed skip & 0.186 & 2.43 & 0.66 & 0.11 \\
Llama-3.2-1B & L13 & transposed skip & 0.300 & 15.8 & 0.35 & 0.17 \\
Llama-3.2-1B & L14 & transposed skip & 0.286 & 20.6 & 0.56--0.62 & 0.06--0.07 \\
Qwen3-0.6B & L22 & norm gain kept & 0.441 & 0.701 & 0.48--2.08 & 0.17--0.37 \\
Gemma-2-2B & L22 & norm gain removed & 0.390 & 0.425 & 0.60--1.00 & 0.13--0.26 \\
Gemma-3-1B & L22 & norm gain kept & 0.398 & 0.932 & 1.05 & 0.32 \\
Gemma-3-270M & L15 & norm gain kept & 0.172 & 9.84 & 0.58--0.94 & 0.14--0.21 \\
\midrule
Llama-3.2-1B & L11 & transposed skip & 0.204 & 3.42 & 0.27--0.45 & 0.13--0.16 \\
Llama-3.2-1B & L12 & transposed skip & 0.273 & 6.10 & 0.35--0.61 & 0.18--0.23 \\
Llama-3.2-1B & L15 & transposed skip & 0.143 & 9.25 & 0.43--0.50 & 0.01--0.02 \\
Qwen3-0.6B & L20 & norm gain kept & 0.412 & 2.36 & 0.59--1.47 & 0.33 \\
Qwen3-0.6B & L23 & norm gain kept & 0.444 & 2.02 & 0.70 & 0.30 \\
Gemma-2-2B & L20 & norm gain removed & 0.401 & 0.437 & 0.77--1.08 & 0.21--0.23 \\
Gemma-2-2B & L24 & norm gain removed & 0.255 & 0.306 & 1.09 & 0.21 \\
Gemma-3-1B & L17 & norm gain kept & 0.164 & 0.851 & 0.51--1.40 & 0.14--0.18 \\
Gemma-3-270M & L12 & norm gain kept & 0.126 & 11.1 & 0.46--1.03 & 0.11--0.14 \\
\midrule
Gemma-3-270M affine-skip & L15 & gain kept, skip not transposed & 0.152 & 0.739$^{\ast}$ & n/r & n/r \\
\bottomrule
\end{tabular}

%% file: tables/matrix.tex
\begin{tabular}{@{}lrrrrrr@{}}
\toprule
Cell & $|\Delta y|$ & \multicolumn{2}{c}{$c=0.05$} & \multicolumn{3}{c}{$c=1$} \\
 & median & Taylor & TC & Taylor & TC & Ridge \\
\midrule
Llama-3.2-1B L10 capital & 1.60 & 0.057 & 0.789 & 1.037 & 0.299 & 0.871 \\
Llama-3.2-1B L13 SVA & 1.27 & 0.107 & 0.512 & 0.778 & 0.334 & 0.242 \\
Llama-3.2-1B L14 IOI & 1.20 & 0.021 & 0.386 & 0.967 & 0.144 & 0.915 \\
Llama-3.2-1B L14 pronoun & 2.42 & 0.147 & 0.563 & 1.374 & 0.175 & 0.135 \\
Qwen3-0.6B L22 capital & 2.14 & 0.038 & 0.658 & 0.522 & 0.283 & 0.647 \\
Qwen3-0.6B L22 IOI & 0.68 & 0.016 & 1.005 & 0.308 & 0.987 & 0.656 \\
Gemma-2-2B L22 capital & 2.36 & 0.025 & 0.880 & 0.544 & 0.428 & 0.899 \\
Gemma-2-2B L22 pronoun & 1.19 & 0.099 & 0.565 & 1.395 & 0.269 & 0.157 \\
Gemma-2-2B L22 SVA & 0.98 & 0.059 & 1.066 & 0.452 & 0.187 & 0.235 \\
Gemma-3-1B L22 capital & 0.79 & 0.052 & 0.979 & 0.942 & 0.572 & 0.836 \\
Gemma-3-270M L15 capital & 1.19 & 0.087 & 0.768 & 1.020 & 0.323 & 0.685 \\
Gemma-3-270M L15 pronoun & 2.52 & 0.120 & 1.266 & 1.280 & 0.101 & 0.265 \\
\bottomrule
\end{tabular}

%% file: tables/replication.tex
\begin{tabular}{@{}lllrrrrrrl@{}}
\toprule
 & & & \multicolumn{2}{c}{$c=0.05$} & \multicolumn{4}{c}{$c=1$} & \\
Model & Layer & Readout & Taylor & TC & Taylor & TC & Ridge & IG4 & Strict \\
\midrule
Llama-3.2-1B & L11 & capital & 0.056 & 0.588 & 0.781 & 0.160 & 0.788 & 0.0051 & yes \\
Llama-3.2-1B & L11 & pronoun & 0.066 & 0.517 & 0.315 & 0.335 & 0.130 & 0.0157 & no \\
Llama-3.2-1B & L11 & SVA & 0.050 & 1.106 & 0.869 & 1.194 & 0.453 & 0.0105 & no \\
Llama-3.2-1B & L12 & capital & 0.062 & 0.744 & 0.721 & 0.190 & 0.882 & 0.0066 & yes \\
Llama-3.2-1B & L12 & SVA & 0.077 & 0.779 & 1.183 & 0.323 & 0.290 & 0.0190 & yes \\
Llama-3.2-1B & L15 & IOI & 0.035 & 0.838 & 0.657 & 0.630 & 0.939 & 0.0092 & no \\
Llama-3.2-1B & L15 & pronoun & 0.048 & 1.960 & 1.375 & 1.783 & 0.419 & 0.0109 & no \\
Qwen3-0.6B & L20 & capital & 0.124 & 1.440 & 1.150 & 0.576 & 0.779 & 0.0246 & yes \\
Qwen3-0.6B & L20 & SVA & 0.036 & 0.930 & 1.080 & 0.852 & 0.386 & 0.0121 & yes \\
Qwen3-0.6B & L23 & capital & 0.057 & 0.840 & 0.543 & 0.365 & 0.807 & 0.0083 & yes \\
Gemma-2-2B & L20 & capital & 0.076 & 1.410 & 1.058 & 0.261 & 0.925 & 0.0072 & yes \\
Gemma-2-2B & L20 & pronoun & 0.236 & 0.986 & 1.761 & 0.482 & 0.253 & 0.0321 & yes \\
Gemma-2-2B & L24 & capital & 0.037 & 1.263 & 1.321 & 0.823 & 0.800 & 0.0188 & yes \\
Gemma-3-1B & L17 & capital & 0.072 & 0.974 & 0.738 & 0.250 & 0.717 & 0.0093 & yes \\
Gemma-3-1B & L17 & pronoun & 0.020 & 0.817 & 0.502 & 0.444 & 0.276 & 0.0028 & yes \\
Gemma-3-270M & L12 & capital & 0.109 & 1.030 & 1.127 & 0.324 & 0.915 & 0.0134 & yes \\
Gemma-3-270M & L12 & pronoun & 0.018 & 0.709 & 0.338 & 0.301 & 0.261 & 0.0027 & no \\
\bottomrule
\end{tabular}

%% file: tables/ig4.tex
\begin{tabular}{@{}lrrrl@{}}
\toprule
Cell & TC & IG4 & Ratio & IG4 $-$ TC [95\% CI] \\
\midrule
Gemma-3-270M L15 pron. & 0.101 & 0.0036 & 28 & $[-0.113,-0.085]$ \\
Gemma-3-1B L22 cap. & 0.572 & 0.0122 & 47 & $[-0.661,-0.471]$ \\
Gemma-2-2B L22 SVA & 0.187 & 0.0076 & 25 & $[-0.203,-0.156]$ \\
Qwen3-0.6B L22 cap. & 0.283 & 0.0039 & 73 & $[-0.319,-0.239]$ \\
Qwen3-0.6B L22 IOI & 0.987 & 0.0022 & 449 & $[-1.000,-0.970]$ \\
Llama-3.2-1B L14 IOI$^\ddagger$ & 0.139 & 0.0024 & 57 & $[-0.172,-0.112]$ \\
\bottomrule
\end{tabular}

%% file: tables/single-270m.tex
\begin{tabular}{@{}lrrr@{}}
\toprule
Predictor & Full $c=1$ & Proj.\ $c=1$ & Full $c=0.05$ \\
\midrule
Public transcoder & 0.1011 & 0.1107 & 1.1746 \\
Native Taylor & 1.2996 & 1.2809 & 0.1210 \\
Frozen recip.\ mask & 1.0835 & 1.0806 & 1.1016 \\
FIT class-tmpl.\ mean & 0.5773 & 0.5794 & 1.2772 \\
FIT ridge & 0.2805 & 0.3253 & 1.7381 \\
Zero change & 1.0000 & 1.0000 & 1.0000 \\
\bottomrule
\end{tabular}

%% file: tables/edit-path.tex
\begin{tabular}{@{}rrrrrl@{}}
\toprule
Dose & \multicolumn{2}{c}{Post-normalization} & \multicolumn{2}{c}{Pre-normalization} & \\
 & Taylor & TC & Taylor & TC & $\Delta g$ [95\% CI] \\
\midrule
0.05 & 0.1210 & 1.1746 & 0.1216 & 1.1582 & $+0.01698\;[+0.00890,+0.02550]$ \\
0.50 & 1.2427 & 0.3673 & 1.2480 & 0.3721 & $+0.00060\;[-0.00386,+0.00558]$ \\
1.00 & 1.2996 & 0.1011 & 1.3032 & 0.1011 & $+0.00353\;[+0.00296,+0.00404]$ \\
\bottomrule
\end{tabular}

%% file: tables/ridge-cv.tex
\begin{tabular}{@{}lrrrrrr@{}}
\toprule
 & \multicolumn{3}{c}{$c = 0.05$} & \multicolumn{3}{c}{$c = 1.0$} \\
\cmidrule(lr){2-4}\cmidrule(lr){5-7}
Cell & Fixed & CV ($\lambda^\ast$) & Diff [95\% CI] & Fixed & CV ($\lambda^\ast$) & Diff [95\% CI] \\
\midrule
Gemma-3-270M L15 pronoun & 1.664 & 1.638 (31.6) & $-0.025\;[-0.042,-0.008]$ & 0.269 & 0.254 (31.6) & $-0.015\;[-0.024,-0.006]$ \\
Gemma-2-2B L22 SVA & 0.387 & 0.383 (100) & $-0.004\;[-0.010,+0.000]$ & 0.202 & 0.202 (100) & $-0.001\;[-0.003,+0.001]$ \\
Llama-3.2-1B L14 IOI & 0.681 & 0.685 (316) & $+0.004\;[-0.007,+0.015]$ & 0.887 & 0.906 (316) & $+0.019\;[-0.0004,+0.040]$ \\
Qwen3-0.6B L22 capital & 0.667 & 0.667 (31.6) & $-0.001\;[-0.003,+0.001]$ & 0.622 & 0.622 (0.01) & $+0.000\;[+0.000,+0.000]$ \\
Llama-3.2-1B L11 SVA & 0.813 & 0.814 (100) & $+0.001\;[-0.003,+0.004]$ & 0.431 & 0.428 (100) & $-0.002\;[-0.007,+0.002]$ \\
\bottomrule
\end{tabular}

%% file: tables/twol0.tex
\begin{tabular}{@{}lrrrr@{}}
\toprule
Cell & \shortstack{Public\\TC} & \shortstack{Uncentered\\$\text{Top-}2L_0(h)$} & \shortstack{Gen-text centered\\$\text{Top-}2L_0(h-\bar{h}_{\mathrm{gen}})$} & \shortstack{Task-FIT centered\\$\text{Top-}2L_0(h-\bar{h}_{\mathrm{FIT}})$} \\
\midrule
Gemma-3-270M L15 pron. & 0.101 & 0.212 [$+0.096,+0.126$] & 0.118 [$-0.000,+0.033$] & \textbf{0.068} [$-0.048,-0.021$] \\
Gemma-2-2B L22 SVA & 0.187 & 0.426 [$+0.207,+0.271$] & 0.187 [$-0.028,+0.026$] & \textbf{0.158} [$-0.059,-0.001$] \\
Llama-3.2-1B L14 IOI & 0.144 & 0.258 [$+0.067,+0.173$] & 0.220 [$+0.045,+0.108$] & 0.161 [$-0.019,+0.049$] \\
Qwen3-0.6B L22 cap. & 0.283 & 0.299 [$-0.019,+0.055$] & 0.294 [$-0.022,+0.050$] & \textbf{0.225} [$-0.091,-0.026$] \\
Llama-3.2-1B L11 SVA (fail) & 1.194 & \textbf{0.722} [$-0.582,-0.374$] & \textbf{0.753} [$-0.551,-0.341$] & \textbf{0.779} [$-0.520,-0.313$] \\
\bottomrule
\end{tabular}

%% file: tables/larger-fit.tex
\begin{tabular}{@{}llll@{}}
\toprule
Readout & 4B FIT & 12B FIT & 27B FIT \\
\midrule
Capital & \textbf{0.5460} & 0.3430 / 0.1123 & \textbf{0.5411} \\
Pronoun & 0.0997 / 0.2989 & 0.0387 / 0.4193 & 0.0920 / 0.0611 \\
SVA & 0.1200 / \textbf{1.1594} & 0.0821 / \textbf{0.7611} & 0.0882 / 0.0872 \\
IOI & 0.0866 / 0.1168 & 0.1373 / 0.0974 & 0.0872 / 0.0649 \\
\bottomrule
\end{tabular}

%% file: tables/larger-gemma.tex
\begin{tabular}{@{}llrrlll@{}}
\toprule
Checkpoint & Readout & Blocks & Signal & Taylor $-$ TC, $c=0.05$ & TC $-$ Taylor, $c=1$ & IG4 $-$ TC, $c=1$ \\
\midrule
4B L22 & Capital$^\dagger$ & 64 & 0.4122 & $-0.2472\;[-0.3950,-0.1153]$ & $-0.6409\;[-0.7698,-0.4869]$ & $-0.2600\;[-0.3205,-0.2070]$ \\
4B L22 & SVA & 32 & 0.7223 & $-0.6647\;[-0.7565,-0.5906]$ & $+0.0817\;[+0.0389,+0.1229]$ & $-0.3405\;[-0.3691,-0.3114]$ \\
12B L31 & SVA & 32 & 0.7395 & $-1.0595\;[-1.4099,-0.7292]$ & $-0.3806\;[-0.4422,-0.3169]$ & $-0.3690\;[-0.4131,-0.3241]$ \\
27B L40 & Capital & 64 & 0.5303 & $-0.2454\;[-0.3368,-0.1583]$ & $-0.8199\;[-0.9063,-0.7591]$ & $-0.1664\;[-0.2199,-0.1283]$ \\
\bottomrule
\end{tabular}